\documentclass[letterpaper]{article}

\usepackage[preprint]{aaai2027}
\usepackage[hyphens]{url}
\usepackage{graphicx}
\usepackage{natbib}
\usepackage{caption}
\usepackage{booktabs}
\usepackage{multirow}
\usepackage{amssymb}
\usepackage{amsmath}

\title{SAMTeacher: Student-Conditioned Online Pseudo-Label Regeneration for Weakly Supervised Camouflaged Object Detection}

\author{Xinglin Han, Qing Zhang*, Luyang Tian, Jiayun Wu}
\affiliations{
    Faculty of Intelligence Technology, Shanghai Institute of Technology, Shanghai, China\\
    hanxinglin1113@163.com (Xinglin Han)
}

\begin{document}

\maketitle

\begin{abstract}
Weakly supervised camouflaged object detection (WSCOD) reduces reliance on dense masks, but point, box, and scribble annotations do not provide both complete object extents and precise boundaries. The Segment Anything Model (SAM) can convert prompts derived from these annotations into dense masks, yet the domain gap with camouflage scenes may make masks generated solely from annotation-derived prompts unreliable. Offline SAM-assisted WSCOD methods generate pseudo-labels before detector training and keep them fixed, leaving the evolving detector's COD-specific spatial evidence unused. Although this evidence could help condition subsequent pseudo-label generation, the student predictions encoding it may contain segmentation errors and are therefore unreliable as direct training targets. We therefore propose SAMTeacher, an online framework centered on Student-Conditioned Online Pseudo-Label Regeneration (SCPR). After a warm-up using only annotation-derived prompts, each iteration first obtains the student logits. A detached copy of these logits is then passed to the frozen SAM as a mask prompt, together with the annotation-derived prompt. The resulting pseudo-label supervises the original logits from the same forward pass, so the student prediction conditions supervision without serving directly as its own target. PEG distills SAM's image embedding into student features, AFE refines uncertainty-aware decoding, and ADVL regularizes the shared student through a PEG-bypassed auxiliary view. SAM and the auxiliary view are removed at inference. Experiments on three WSCOD benchmarks demonstrate strong performance under point, box, and scribble supervision.
\end{abstract}

\section{Introduction}
\label{sec:intro}

Camouflaged object detection (COD) aims to segment objects that blend into their surroundings through similar colors, textures, or patterns~\citep{COD1,COD2,SINet,cod,UGTR}. Although fully supervised methods perform well, low foreground-background contrast and ambiguous contours make dense masks costly and difficult to annotate consistently. Weakly supervised COD (WSCOD) reduces this burden by using point~\citep{PCOD_2024}, box~\citep{SAM-COD}, or scribble~\citep{scribble_loss} annotations. However, all three provide only incomplete spatial evidence: points indicate object locations without their extent, boxes lack precise object contours, and scribbles cover only fragmented regions. Therefore, WSCOD must learn complete masks from spatially incomplete supervision, making the design of complementary training signals a central concern. Importantly, the usefulness of such signals depends not only on how they are constructed, but also on how they interact with the detector during optimization.

\begin{figure}[!t]
\centering
\includegraphics[width=\linewidth]{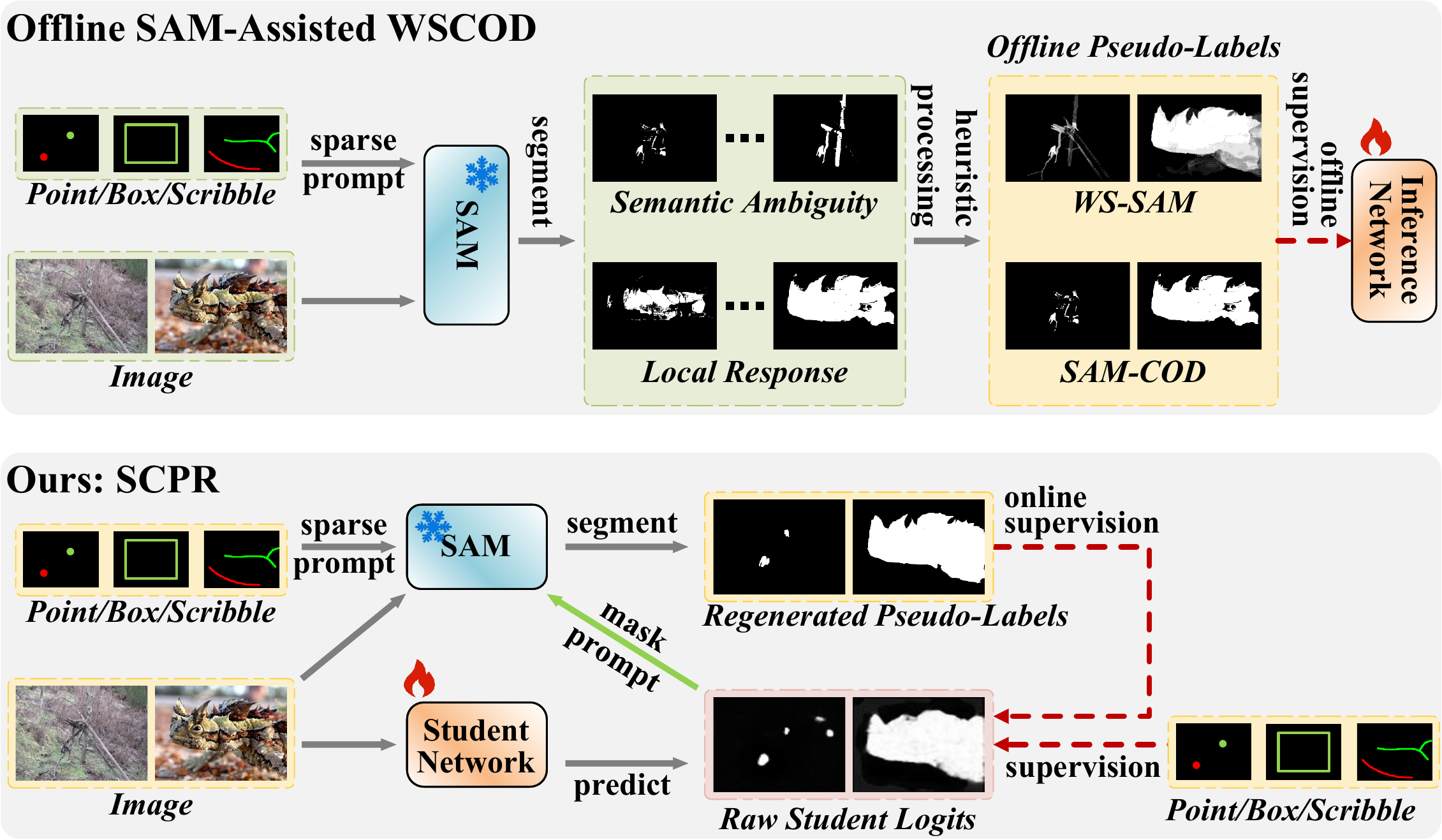}
\caption{Comparison between Offline SAM-Assisted WSCOD (top) and our SCPR (bottom).}
\label{fig:fusion}
\end{figure}

Among such complementary signals, the Segment Anything Model (SAM)~\citep{SAM} provides a general-purpose object segmentation prior. It can convert prompts constructed from weak annotations into dense masks that serve as pseudo-label supervision. However, the domain discrepancy between SAM's pretraining data and camouflage scenes may make masks generated solely from annotation-derived prompts unreliable~\citep{sam_can't_1}. Representative SAM-assisted WSCOD methods, such as WS-SAM and SAM-COD, generate these pseudo-labels before detector training and keep them fixed throughout optimization (Fig.~\ref{fig:fusion}). Consequently, the pseudo-label supervision received by the detector is determined entirely before the detector itself begins to learn.

Once training begins, however, the WSCOD detector progressively adapts to camouflage training data, and its evolving predictions may capture COD-specific spatial evidence complementary to SAM's generic object segmentation prior. Because offline pipelines do not revisit the pseudo-label generator after training starts, this newly acquired evidence cannot influence subsequent supervision. Nevertheless, the detector prediction should not simply replace the initial pseudo-label: it is not guaranteed to be more accurate and may contain its own segmentation errors, so using it directly as a training target could reinforce these errors. This suggests a different role for the detector prediction: rather than serving as supervision itself, it can condition pseudo-label generation. Specifically, the prediction can serve as a mask prompt for SAM, while annotation-derived prompts preserve human-provided spatial guidance. In this way, pseudo-label supervision can respond to the detector's evolving state without treating its prediction as ground truth.

Building on this formulation, we propose SAMTeacher, an online WSCOD framework centered on Student-Conditioned Online Pseudo-Label Regeneration (SCPR). Following a warm-up in which SAM is prompted only by annotation-derived guidance, each subsequent iteration first obtains the current student logits and then supplies their detached version to the frozen SAM as a mask prompt, together with the annotation-derived prompt. SAM decodes a regenerated pseudo-label that supervises the logits from the same student forward pass. Within pseudo-label generation, the student prediction therefore serves only as a conditioning signal rather than as a training target, and gradients update only the student. Unlike existing SAM feedback schemes~\citep{P2P,S2C,ReSAM}, SCPR integrates pseudo-label regeneration directly into detector optimization while keeping SAM frozen. SAM is removed at inference.

The quality of online regeneration depends in part on the student prediction supplied as the SAM mask prompt. Although masks decoded from annotation-derived prompts may be unreliable, SAM's image embedding may still retain general object-level structure. We therefore introduce a pseudo embedding generator (PEG) to distill this representation into student features and ambiguity-aware feature enhancement (AFE) to refine top-down decoding at locations with high prediction uncertainty. Because the resulting main-view prediction is produced from PEG-enhanced features, asymmetric dual-view learning (ADVL) adds a PEG-bypassed auxiliary view to regularize the components shared across the two views. Together, these components construct and regularize the student pathway that produces the evolving mask prompt for SCPR. The main contributions of this work are summarized as follows:
\begin{itemize}
\item We propose SCPR, which uses detached student logits and annotation-derived prompts to condition a frozen SAM, regenerating pseudo-label supervision online without treating student predictions as targets.

\item We build SAMTeacher around SCPR: PEG distills the frozen SAM image embedding into student features, AFE refines uncertainty-aware decoding, and ADVL regularizes the shared student through a PEG-bypassed auxiliary view.

\item Experiments demonstrate strong performance under point, box, and scribble supervision. Controlled NC4K comparisons show consistent MAE reductions over offline prompting, while SOD results suggest broader applicability.
\end{itemize}

\section{Related Work}

\noindent{\textbf{Weakly Supervised Camouflaged Object Detection.}}
Existing WSCOD methods recover dense masks from incomplete annotations through cue propagation and COD-specific regularization. Methods adapted from weakly supervised SOD~\citep{SS_SOD_2020,SCWS_SOD_2021} propagate annotated cues using color- or edge-based smoothness. CRNet~\citep{scribble_loss} imposes multi-view consistency, P-COD~\citep{PCOD_2024} expands point supervision through contrastive learning, MiNet~\citep{MiNet_2024} couples region and edge cues, and PRLNet~\citep{PRLNet} combines multi-view regularization with boundary reinforcement. These methods derive complementary supervision mainly from weak annotations and in-domain relations, but recovering complete objects remains difficult under foreground-background ambiguity. General-purpose segmentation priors provide an additional source of object-level guidance.

\noindent{\textbf{SAM-Assisted Weakly Supervised Camouflaged Object Detection.}}
Existing pseudo-label-based SAM-assisted WSCOD methods construct dense pseudo-labels from weak prompts before detector training. WS-SAM~\citep{WS_SAM_2023} and FCT-SAM~\citep{FCT-SAM} fuse high-confidence masks across augmented views, while SAM-COD~\citep{SAM-COD,SAM-COD+} supports point, box, and scribble annotations with a scribble prompt adapter and a Semantic Matcher. Despite these different reliability mechanisms, their pseudo-labels remain fixed during detector optimization. FCL-COD~\citep{fcl-cod} instead adapts SAM to camouflage scenes through frequency-aware low-rank adaptation and contrastive learning. SCPR focuses on supervision generation by regenerating student-conditioned pseudo-labels during detector optimization.

\begin{figure*}[t]
\centering
\includegraphics[width=\linewidth]{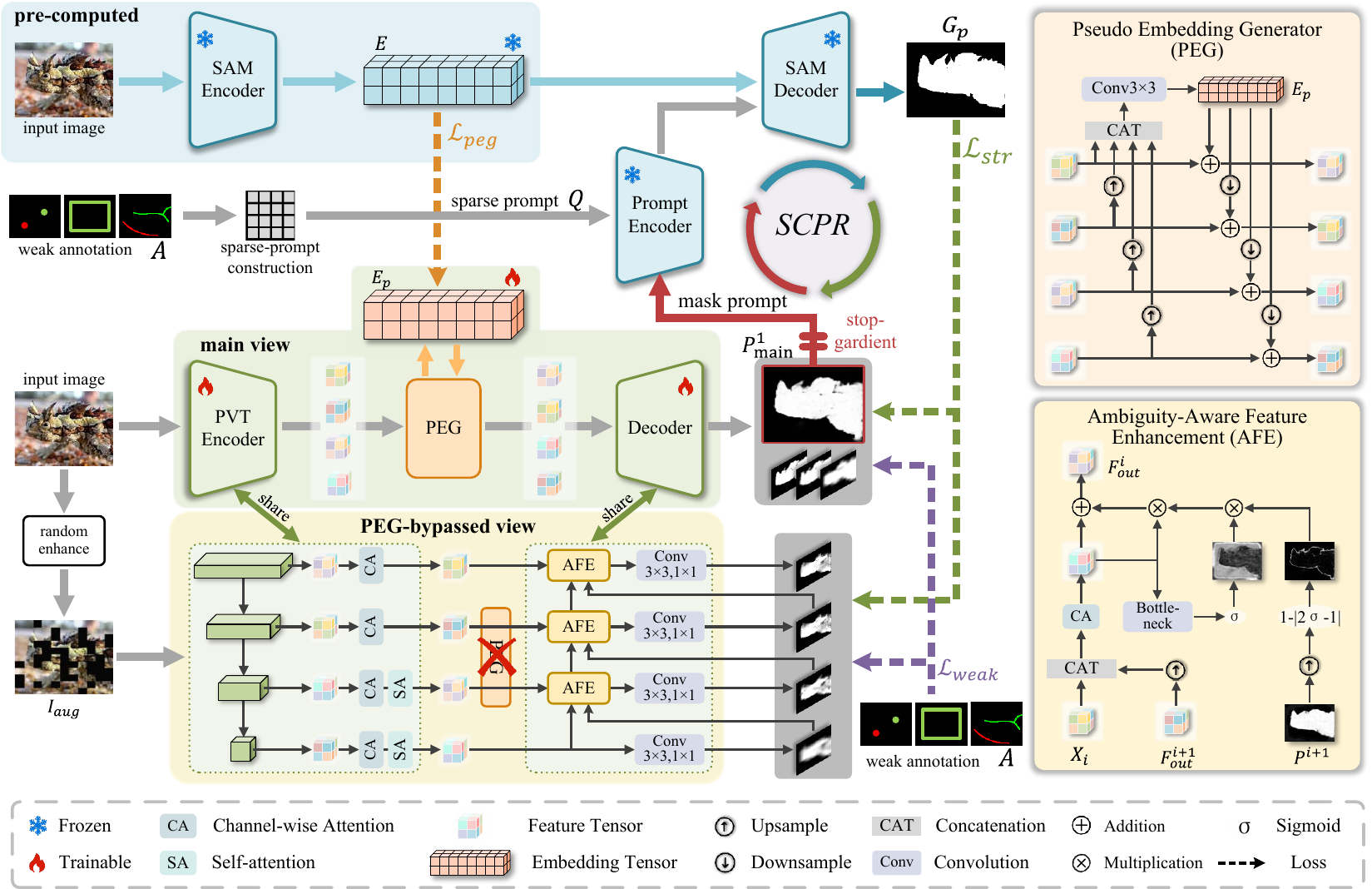}
\caption{Overview of SAMTeacher with SCPR, PEG, AFE, and ADVL (main view and PEG-bypassed view). SAM and the PEG-bypassed view are used only during training.}
\label{fig:framework}
\end{figure*}

\noindent{\textbf{Task-Model Feedback with SAM.}}
Beyond COD, several methods establish feedback between task models and SAM. P2P~\citep{P2P} alternates learned box prompting with SAM refinement before downstream retraining. S2C~\citep{S2C} converts class activation maps into point prompts and transfers SAM supervision to a classifier. ReSAM~\citep{ReSAM} converts coarse masks into box prompts while adapting SAM for remote-sensing segmentation. Their feedback relies on staged retraining, classifier-level transfer, or SAM adaptation. SCPR instead keeps SAM frozen and uses detached dense student logits through its mask-refinement interface. The regenerated mask then supervises the student logits from the same forward pass.

\noindent{\textbf{Relation to Semi-Supervised COD.}}
In the semi-supervised COD setting, a subset of training images has dense masks and the remaining images are unlabeled. ST-SAM~\citep{ST-SAM} refines detector predictions with SAM and progressively adds selected unlabeled images with their pseudo-labels to the training set. SEE~\citep{SEE} covers both weakly and semi-supervised settings. It derives SAM prompts from multi-view predictions of an exponential-moving-average teacher and trains the student with selected masks from a pseudo-label pool. In our weakly supervised setting, every training image carries a point, box, or scribble annotation of the selected type. This annotation directly supervises the detector through the weak loss and provides the spatial prompt for SAM. After warm-up, the frozen SAM combines that prompt with the current student's detached mask logits and produces a dense target for the same student update. The two ADVL views are derived from the same weakly annotated image and share this regenerated target.

\section{Methodology}

The overall framework is illustrated in Fig.~\ref{fig:framework}. After warm-up, SCPR combines detached main-view logits with annotation-derived prompts to regenerate pseudo-labels through a frozen SAM. PEG injects a distilled pseudo embedding into student features, AFE refines top-down decoding, and ADVL regularizes the shared student through a PEG-bypassed auxiliary view. At inference, only the PEG-enhanced main-view student is retained.

\subsection{Student-Conditioned Online Pseudo-Label Regeneration (SCPR)}

During pretraining, SAM learned iterative mask refinement by taking previous-iteration unthresholded mask logits as a dense prompt~\citep{SAM}. SCPR directly reuses this frozen mask-prompt interface with detached student logits and annotation-derived prompts.

\noindent{\textbf{Annotation-Derived Prompts.}}
Let $A$ denote the point, box, or scribble annotation of input image $I$, and let $Q$ denote the SAM prompt constructed from $A$. $A$ directly supervises the student through the annotation-specific weak loss, whereas $Q$ guides SAM pseudo-label generation. Points and boxes use SAM's native interfaces. For scribbles, grid-based random sampling (GRS) partitions the image into non-overlapping cells and samples at most one foreground and one background point per cell each epoch, producing spatially distributed and varying prompts~\citep{SAM-COD+}.

\noindent{\textbf{Student-Conditioned SAM Decoding.}}
Let $E$ denote the frozen SAM image embedding of $I$. After warm-up, SCPR generates the hard pseudo-label at iteration $t$ as
\begin{equation}
G_{p,t}=
\mathcal{D}_{\mathrm{SAM}}\!\left(
E+
\mathcal{E}_{\mathrm{mask}}\!\left(
\operatorname{sg}\!\left(\operatorname{BI}(P_{\mathrm{main},t}^1)\right)
\right)
,
\mathcal{E}_{\mathrm{sparse}}(Q)
\right),
\end{equation}
where $P_{\mathrm{main},t}^1$ denotes the highest-resolution main-view logits, $\operatorname{BI}(\cdot)$ resizes them to $256\times256$ without sigmoid activation, and $\operatorname{sg}(\cdot)$ denotes stop-gradient. $\mathcal{E}_{\mathrm{sparse}}$ and $\mathcal{E}_{\mathrm{mask}}$ are SAM's frozen sparse-prompt and mask-prompt encoders, respectively, while $\mathcal{D}_{\mathrm{SAM}}$ is its frozen mask decoder followed by standard upsampling and thresholding in single-mask mode. SAM's fixed positional encoding is omitted for clarity.

During the one-epoch warm-up, before the student prediction becomes an informative mask prompt, the student-derived mask prompt is omitted and $G_{p,t}$ is generated from $Q$ alone. Thereafter, the regenerated pseudo-label serves as a stop-gradient target for the original logits from the same forward pass. Detaching the logits and freezing SAM prevent gradients from passing through pseudo-label generation. SCPR thus conditions SAM on the evolving student but neither explicitly identifies erroneous regions nor guarantees monotonic pseudo-label improvement. For efficiency, frozen SAM image embeddings are cached, so online generation invokes only the prompt encoder and mask decoder. The iteration index is omitted below.

\subsection{Student Network for SCPR}
The student produces the dense logits used as the SCPR mask prompt. It employs a PVT-v2 encoder~\citep{pvtv2} to extract hierarchical features $\{F_i\}_{i=1}^4$ from $I$. Channel attention~\citep{SENet} at all levels and additional self-attention~\citep{self_attn} at the third and fourth levels yield $\{\hat F_i\}_{i=1}^4$. PEG transfers information from SAM's image embedding into these features, while AFE refines them during top-down decoding using prediction uncertainty.

\noindent{\textbf{Pseudo Embedding Generator (PEG).}}
Although masks decoded from annotation-derived prompts may be unreliable, SAM's frozen image embedding $E$ may retain useful object-level structure. PEG transfers this structure to the student representation used to produce the SCPR mask prompt. We resize the main-view features $\{\hat F_i\}_{i=1}^4$ to a common spatial resolution, concatenate them, and project the result into a pseudo embedding $E_p$ with the same shape as $E$. We optimize $\mathcal{L}_{\mathrm{peg}}=\operatorname{MSE}(E_p,E)$, where the frozen $E$ serves as the distillation target and $E_p$ is generated entirely from student features. To inject $E_p$ into the feature hierarchy, it is projected and resized to each scale, yielding $\widetilde F_i=\hat F_i+\operatorname{BI}_i(\operatorname{Proj}_i(E_p))$, where $\operatorname{Proj}_i(\cdot)$ and $\operatorname{BI}_i(\cdot)$ match the channels and resolution of $\hat F_i$. The main view uses $\{\widetilde F_i\}_{i=1}^4$, whereas the ADVL auxiliary view bypasses PEG and retains $\{\hat F_i\}_{i=1}^4$. Because $E_p$ is produced solely from student features, PEG requires no SAM image embedding at inference.

\noindent{\textbf{Ambiguity-Aware Feature Enhancement (AFE).}}
AFE refines top-down decoding by jointly considering uncertainty in the preceding coarser prediction and relevance estimated from the current fused feature. For a given view, let $X_i$ denote its decoder input, where $X_i=\widetilde F_i$ with PEG and $X_i=\hat F_i$ otherwise. We initialize $F_{out}^{4}=X_4$ and perform top-down fusion for $i\in\{3,2,1\}$:
\begin{equation}
F_f^i=\operatorname{CA}\!\left(\operatorname{Cat}\!\left(X_i,\operatorname{ConvT}(F_{out}^{i+1})\right)\right),
\end{equation}
where $\operatorname{CA}$, $\operatorname{Cat}$, and $\operatorname{ConvT}$ denote channel attention, concatenation, and transposed convolution, respectively. A prediction head produces logits $P^i$ from each $F_{out}^i$. For $i\in\{3,2,1\}$, the preceding coarser prediction $P^{i+1}$ defines the uncertainty map
\begin{equation}
U_i=1-\left|2\sigma\!\left(\operatorname{BI}_i(P^{i+1})\right)-1\right|,
\end{equation}
which peaks where the foreground probability approaches $0.5$. A lightweight bottleneck generator followed by sigmoid maps $F_f^i$ to a channel-spatial attention map $M_{\mathrm{att}}^i\in[0,1]$ with the same shape as $F_f^i$. We then enhance the fused feature as
\begin{equation}
F_{out}^i=F_f^i+U_i\otimes M_{\mathrm{att}}^i\otimes F_f^i,
\end{equation}
where $\otimes$ denotes element-wise multiplication and $U_i$ is broadcast across channels. The operation amplifies features at locations that are both prediction-uncertain and emphasized by the learned attention map. Because $U_i$ is not detached, supervision at level $i$ can also update the preceding coarse prediction $P^{i+1}$.

\subsection{Asymmetric Dual-View Learning (ADVL)}

Because the SCPR mask prompt is produced by the PEG-enhanced main view, ADVL adds a PEG-bypassed auxiliary view to regularize the shared student rather than using PEG-enhanced features as its only training pathway. The main view uses $\{\widetilde F_{\mathrm{main},i}\}_{i=1}^4$, and its highest-resolution logits $P_{\mathrm{main}}^1$ provide the student mask prompt for SCPR. The auxiliary image undergoes patch masking and photometric augmentation followed by a geometric transformation $T_g$, while its forward pass bypasses PEG and uses $\{\hat F_{\mathrm{aug},i}\}_{i=1}^4$. All components except PEG are shared, producing $\{P_{\mathrm{main}}^i\}_{i=1}^4$ and $\{P_{\mathrm{aug}}^i\}_{i=1}^4$. The auxiliary predictions are aligned with the main-view coordinates:
\begin{equation}
\bar P_{\mathrm{aug}}^i=T_g^{-1}(P_{\mathrm{aug}}^i).
\end{equation}
After coordinate alignment, both views are independently supervised by $A$ and the same $G_p$ generated from the main-view prediction, including auxiliary regions removed by patch masking. ADVL introduces no explicit cross-view consistency loss. The auxiliary view therefore trains the shared components without PEG enhancement, whereas the main view supplies the SCPR prompt and is retained at inference.

\subsection{Loss Function}

All predictions are bilinearly resized to the input resolution before loss computation. Each prediction is jointly supervised by the original weak annotation $A$ and the regenerated dense pseudo-label $G_p$:
\begin{equation}
\mathcal{L}_{\mathrm{seg}}(\{P^i\}_{i=1}^4,A,G_p)
=
\sum_{i=1}^{4}w_i
\left[
\mathcal{L}_{\mathrm{weak}}(P^i,A)
+
\mathcal{L}_{\mathrm{str}}(P^i,G_p)
\right].
\end{equation}
Here, $w_i=2^{1-i}$. $\mathcal{L}_{\mathrm{weak}}$ is partial BCE over annotated pixels for point and scribble supervision and the BoxInst projection loss~\citep{BoxInst} for box supervision. $\mathcal{L}_{\mathrm{str}}$ equally combines weighted BCE, weighted IoU, and Dice losses.

The total objective combines main-view segmentation, aligned auxiliary-view segmentation, and PEG distillation:
\begin{equation}
\begin{split}
\mathcal{L}={}&
\mathcal{L}_{\mathrm{seg}}
(\{P_{\mathrm{main}}^i\}_{i=1}^4,A,G_p)
+
\lambda_{\mathrm{aug}}
\mathcal{L}_{\mathrm{seg}}
(\{\bar P_{\mathrm{aug}}^i\}_{i=1}^4,A,G_p)\\
&+
\lambda_{\mathrm{peg}}\mathcal{L}_{\mathrm{peg}},
\end{split}
\end{equation}
where $\lambda_{\mathrm{aug}}$ and $\lambda_{\mathrm{peg}}$ weight auxiliary-view supervision and PEG distillation, respectively.

\begin{table*}[t]
\centering
{\small
\setlength{\tabcolsep}{1mm}
\begin{tabular}{l|c|cccc|cccc|cccc}
\toprule
\multirow{2}{*}{Method} &
\multirow{2}{*}{Annt.} &
\multicolumn{4}{c}{CAMO (250)} &
\multicolumn{4}{c}{COD10K (2026)} &
\multicolumn{4}{c}{NC4K (4121)} \\
& & $\mathcal{M}\downarrow$ & $S_\alpha\uparrow$ & $E_\phi\uparrow$ & $F^w_\beta\uparrow$
& $\mathcal{M}\downarrow$ & $S_\alpha\uparrow$ & $E_\phi\uparrow$ & $F^w_\beta\uparrow$
& $\mathcal{M}\downarrow$ & $S_\alpha\uparrow$ & $E_\phi\uparrow$ & $F^w_\beta\uparrow$ \\
\midrule
SINet~\citep{SINet} & \multirow{6}{*}{F} & 0.092 & 0.745 & 0.804 & 0.614 & 0.043 & 0.776 & 0.864 & 0.631 & 0.058 & 0.808 & 0.871 & 0.723 \\
MGL-R~\citep{MGL-R} & & 0.088 & 0.788 & 0.812 & 0.665 & 0.037 & 0.814 & 0.851 & 0.660 & 0.050 & 0.833 & 0.867 & 0.740 \\
ZoomNet~\citep{ZoomNet} & & 0.066 & 0.820 & 0.892 & 0.752 & 0.029 & 0.838 & 0.911 & 0.729 & 0.043 & 0.853 & 0.896 & 0.784 \\
FPNet~\citep{FPNet} & & 0.085 & 0.785 & 0.841 & 0.695 & 0.035 & 0.800 & 0.877 & 0.660 & 0.053 & 0.829 & 0.887 & 0.745 \\
FSPNet~\citep{FSPNet} & & 0.050 & 0.856 & 0.928 & 0.799 & 0.026 & 0.851 & 0.930 & 0.735 & 0.035 & 0.879 & 0.937 & 0.816 \\
ZoomNeXt~\citep{zoomnext} & & 0.040 & 0.888 & 0.943 & 0.859 & 0.017 & 0.898 & 0.955 & 0.838 & 0.028 & 0.900 & 0.949 & 0.865 \\
\midrule
P-COD~\citep{PCOD_2024} & \multirow{4}{*}{P} & 0.074 & 0.798 & 0.872 & 0.727 & 0.042 & 0.784 & 0.859 & 0.650 & 0.051 & 0.822 & 0.889 & 0.748 \\
SAM-COD~\citep{SAM-COD,SAM-COD+} & & \underline{0.066} & \underline{0.820} & \underline{0.885} & \underline{0.760} & \underline{0.031} & 0.831 & \underline{0.901} & 0.725 & \underline{0.041} & \underline{0.858} & \underline{0.918} & \underline{0.802} \\
\textbf{Ours (SAM)} & & 0.069 & 0.811 & 0.870 & 0.753 & \underline{0.031} & \underline{0.833} & 0.896 & \underline{0.742} & 0.044 & 0.852 & 0.903 & 0.800 \\
\textbf{Ours (SAM2.1)} & & \textbf{0.057} & \textbf{0.845} & \textbf{0.901} & \textbf{0.801} & \textbf{0.025} & \textbf{0.859} & \textbf{0.921} & \textbf{0.779} & \textbf{0.035} & \textbf{0.877} & \textbf{0.927} & \textbf{0.835} \\
\midrule
SAM-COD~\citep{SAM-COD,SAM-COD+} & \multirow{4}{*}{B} & 0.062 & 0.837 & 0.901 & 0.786 & 0.028 & 0.842 & 0.914 & 0.745 & 0.037 & 0.867 & 0.923 & 0.813 \\
FCL-COD~\citep{fcl-cod} & & 0.050 & \underline{0.862} & \underline{0.915} & 0.824 & \underline{0.022} & \textbf{0.878} & \textbf{0.934} & \textbf{0.808} & \underline{0.033} & \underline{0.885} & \underline{0.928} & \underline{0.846} \\
\textbf{Ours (SAM)} & & \underline{0.049} & \underline{0.862} & \underline{0.915} & \underline{0.828} & 0.024 & 0.855 & 0.926 & 0.789 & 0.035 & 0.874 & 0.924 & 0.836 \\
\textbf{Ours (SAM2.1)} & & \textbf{0.047} & \textbf{0.865} & \textbf{0.919} & \textbf{0.833} & \textbf{0.020} & \underline{0.875} & \underline{0.932} & \underline{0.804} & \textbf{0.030} & \textbf{0.891} & \textbf{0.935} & \textbf{0.856} \\
\midrule
SAM~\citep{SAM} & \multirow{11}{*}{S} & 0.132 & 0.684 & 0.687 & 0.606 & 0.050 & 0.783 & 0.798 & 0.701 & 0.078 & 0.767 & 0.776 & 0.696 \\
SS~\citep{SS_SOD_2020} & & 0.120 & 0.673 & 0.762 & 0.545 & 0.065 & 0.678 & 0.764 & 0.469 & 0.087 & 0.718 & 0.800 & 0.587 \\
SCWS~\citep{SCWS_SOD_2021} & & 0.104 & 0.718 & 0.812 & 0.614 & 0.057 & 0.716 & 0.821 & 0.546 & 0.070 & 0.764 & 0.853 & 0.668 \\
CRNet~\citep{scribble_loss} & & 0.092 & 0.735 & 0.815 & 0.641 & 0.049 & 0.733 & 0.832 & 0.576 & 0.063 & 0.775 & 0.855 & 0.688 \\
WS-SAM~\citep{WS_SAM_2023} & & 0.092 & 0.759 & 0.818 & -- & 0.038 & 0.803 & 0.878 & -- & 0.052 & 0.829 & 0.886 & -- \\
MiNet~\citep{MiNet_2024} & & 0.091 & 0.750 & 0.840 & 0.669 & 0.049 & 0.749 & 0.840 & 0.596 & 0.061 & 0.793 & 0.869 & 0.709 \\
FCT-SAM~\citep{FCT-SAM} & & 0.055 & 0.849 & 0.911 & -- & 0.029 & 0.838 & 0.910 & -- & 0.039 & 0.862 & 0.918 & -- \\
SAM-COD~\citep{SAM-COD,SAM-COD+} & & 0.060 & 0.836 & 0.903 & 0.779 & 0.029 & 0.833 & 0.904 & 0.728 & 0.039 & 0.859 & 0.912 & 0.795 \\
PRLNet~\citep{PRLNet} & & 0.056 & 0.836 & \textbf{0.938} & 0.795 & 0.029 & 0.826 & 0.921 & 0.738 & 0.039 & 0.853 & 0.924 & 0.804 \\
\textbf{Ours (SAM)} & & \underline{0.048} & \underline{0.860} & 0.918 & \underline{0.828} & \underline{0.022} & \underline{0.859} & \underline{0.929} & \underline{0.798} & \underline{0.032} & \underline{0.880} & \underline{0.929} & \underline{0.847} \\
\textbf{Ours (SAM2.1)} & & \textbf{0.045} & \textbf{0.875} & \underline{0.926} & \textbf{0.849} & \textbf{0.021} & \textbf{0.873} & \textbf{0.938} & \textbf{0.811} & \textbf{0.031} & \textbf{0.888} & \textbf{0.934} & \textbf{0.855} \\
\bottomrule
\end{tabular}
}
\caption{Quantitative comparison on CAMO, COD10K, and NC4K. F, P, B, and S denote full-mask, point, box, and scribble supervision, respectively. Best and second-best results within each weak-supervision group are \textbf{bold} and \underline{underlined}. Fully supervised methods are shown only for reference.}
\label{tab:性能大表}
\end{table*}

\section{Experiments}

\subsection{Experimental Setups}
\noindent\textbf{Datasets.} We evaluate on CAMO~\citep{CAMO}, COD10K~\citep{SINet}, and NC4K~\citep{SLSR}. Following prior work~\citep{WS_SAM_2023,SAM-COD+,PRLNet}, we train on 1,000 CAMO and 3,040 COD10K images and test on the remaining 250 CAMO, 2,026 COD10K, and all 4,121 NC4K images. Scribble annotations are from WS-SAM~\citep{WS_SAM_2023}, while point and box annotations are from SAM-COD~\citep{SAM-COD}. Each setting uses only its corresponding annotation type.

\noindent\textbf{Evaluation Metrics.} We use mean absolute error ($\mathcal{M}$), structure-measure ($S_\alpha$)~\citep{Structure-measure}, E-measure ($E_\phi$)~\citep{Enhanced-alignment}, and weighted F-measure ($F^w_\beta$)~\citep{Fmeasure}.

        \noindent\textbf{Implementation Details.}
All images are resized to $512\times512$. The student uses an ImageNet-pretrained PVT-v2-b4~\citep{pvtv2}, and the frozen teacher uses SAM ViT-H~\citep{SAM}. In the SAM2.1 variant, a frozen Hiera-L SAM2.1~\citep{SAM2} replaces SAM in both pseudo-label generation and PEG distillation, with all other settings unchanged. We train for 30 epochs on one NVIDIA RTX A6000 using Adam with a batch size of 2 and a learning rate cosine-annealed from $5\times10^{-5}$ to $1\times10^{-5}$. For scribble supervision, the normalized GRS cell size is $d=0.075$. Student mask prompting begins after a one-epoch warm-up. The auxiliary view uses photometric jitter, Gaussian blur, rotations by integer multiples of $90^\circ$, and masking of 40\% of non-overlapping image patches of size $32\times32$. We set $\lambda_{\mathrm{aug}}=0.4$ and $\lambda_{\mathrm{peg}}=1.0$. Additional details and sensitivity analyses are provided in the supplementary material.

\subsection{Comparison with State-of-the-Art Methods}

\begin{figure*}[!ht]
\centering
\includegraphics[width=\linewidth]{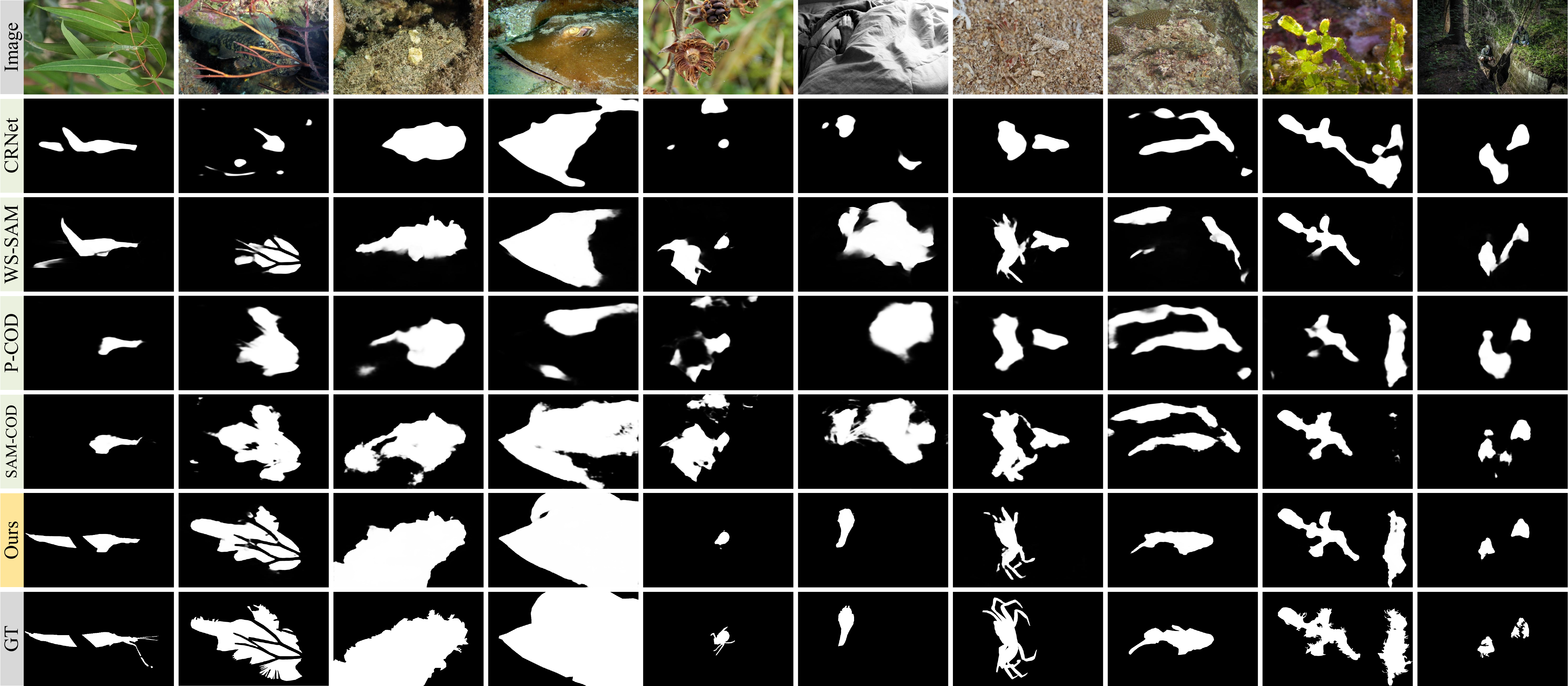}
\caption{Qualitative comparison of the scribble-supervised SAMTeacher (SAM) in challenging camouflage scenarios.}
\label{fig:测试集}
\end{figure*}

\noindent\textbf{Quantitative Comparison.}
Table~\ref{tab:性能大表} compares methods within each annotation category, with fully supervised results included only as references. Using the frozen SAM teacher, our scribble-supervised model outperforms prior weakly supervised methods on 11 of 12 metrics. On COD10K, it improves $S_\alpha$ and $F^w_\beta$ over SAM-COD by 2.6 and 7.0 percentage points, respectively. Replacing SAM with SAM2.1 improves every reported metric across the three datasets and annotation settings, achieving the best results on all 12 point-supervised metrics and 9 of 12 box-supervised metrics. This result shows that SAMTeacher can benefit from a stronger foundation model. These state-of-the-art comparisons evaluate the complete framework. The controlled offline-versus-SCPR comparison below separately isolates the effect of online regeneration.

\noindent\textbf{Qualitative Comparison.}
Figure~\ref{fig:测试集} compares our scribble-supervised SAMTeacher (SAM) variant, rather than the SAM2.1 variant, with SAM-COD, P-COD, WS-SAM, and CRNet. Our method recovers more complete objects under occlusion and scale variation (columns 1--4), suppresses leakage for small or extremely low-visibility objects (columns 5, 6, 8, and 10), and better separates objects from shadows or neighboring instances (columns 7 and 9--10). These examples illustrate improved object completeness and camouflage discrimination.

\noindent\textbf{Computational Cost.}
We report single-GPU wall-clock cost on one NVIDIA RTX A6000. Ours (SAM) requires 0.5 h for one-time image-embedding caching and 5 h for 30-epoch student training, including online SAM prompt encoding and mask decoding, totaling \textbf{5.5 h}. In our reproductions on the same hardware, SAM-COD requires 2.5 h for 30-epoch Semantic Matcher training, 1 h for offline pseudo-label generation and selection, and 2.5 h for 30-epoch detector training, totaling \textbf{6 h}. Our reproduction of WS-SAM on the same hardware requires 2 h for multi-view SAM pseudo-label generation and 5 h for 200-epoch detector training, totaling \textbf{7 h}. At the same $512\times512$ input resolution, our inference model, with SAM and the auxiliary view removed, has $63.14\,\mathrm{M}$ parameters and $64.20\,\mathrm{G}$ FLOPs, compared with $62.64\,\mathrm{M}$/$52.51\,\mathrm{G}$ for SAM-COD and $46.52\,\mathrm{M}$/$49.89\,\mathrm{G}$ for WS-SAM.

\begin{table}[t]
\centering
{
\small
\setlength{\tabcolsep}{1mm}
\begin{tabular}{cllcccc}
\toprule
No. & Supervision & Student &
$\mathcal{M}\downarrow$ & $S_\alpha\uparrow$ & $E_\phi\uparrow$ & $F^w_\beta\uparrow$ \\
\midrule
1 & Offline & Base & 0.044 & 0.869 & 0.910 & 0.795 \\
2 & SCPR & Base & 0.037 & 0.866 & 0.917 & 0.827 \\
3 & Offline & DV & 0.041 & 0.876 & 0.918 & 0.808 \\
4 & SCPR & DV & 0.035 & 0.874 & 0.924 & 0.836 \\
5 & SCPR & ADVL & 0.034 & 0.876 & 0.925 & 0.843 \\
6 & Offline & Full & 0.040 & 0.875 & 0.913 & 0.809 \\
\midrule
7 & SCPR & Full & \textbf{0.032} & \textbf{0.880} & \textbf{0.929} & \textbf{0.847} \\
\bottomrule
\end{tabular}
}
\caption{Component ablation under scribble supervision with SAM on NC4K. Base excludes PEG, AFE, and the auxiliary view. DV adds the auxiliary view. ADVL adds main-only PEG. Full further adds AFE. Offline denotes fixed pseudo-label supervision.}
\label{tab:消融大表}
\end{table}

\subsection{Ablation Study}
\noindent\textbf{Analysis of SCPR.}
With PEG, AFE, and ADVL fixed, replacing fixed pseudo-labels with SCPR (Nos.~6--7 in Table~\ref{tab:消融大表}) improves all four metrics, including $\mathcal{M}$ from 0.040 to 0.032 and $F^w_\beta$ from 0.809 to 0.847.

\begin{figure}[t]
\centering
\includegraphics[width=\linewidth]{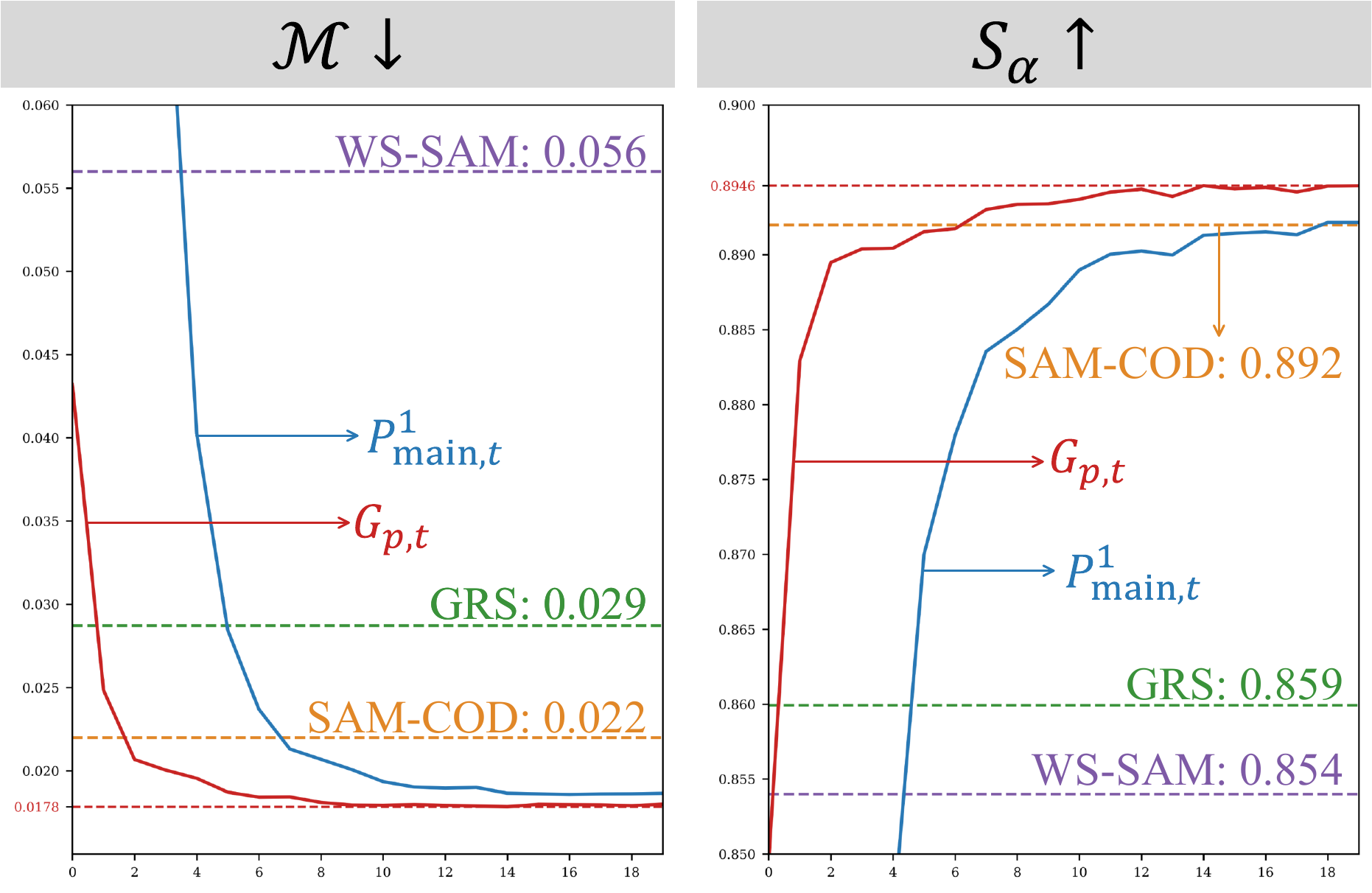}
\caption{Training evolution of $G_{p,t}$ and the sigmoid-transformed $P_{\mathrm{main},t}^1$ under scribble supervision. Horizontal lines show pseudo-label quality for WS-SAM, SAM-COD, and GRS. Dense ground truth is used only for evaluation.}
\label{fig:伪标签折线图}
\end{figure}

Figure~\ref{fig:伪标签折线图} shows that $G_{p,t}$ and $P_{\mathrm{main},t}^1$ evolve synchronously overall, indicating that the regenerated supervision responds to the evolving student state. At every evaluated stage, $G_{p,t}$ achieves lower $\mathcal{M}$ and higher $S_\alpha$ than $P_{\mathrm{main},t}^1$, showing that student-conditioned SAM decoding consistently produces a better pseudo-label than the student prediction used as its mask prompt. After warm-up, $G_{p,t}$ surpasses annotation-only GRS and later SAM-COD. Because neither trajectory improves monotonically, these results support student-conditioned online regeneration rather than guaranteed error correction.

\noindent\textbf{Overall Component Ablation.}
Relative to the Offline Base configuration (No.~1), SCPR (No.~2) reduces $\mathcal{M}$ from 0.044 to 0.037 and improves $F^w_\beta$ from 0.795 to 0.827, while adding DV under offline supervision (No.~3) improves all four metrics. Combining SCPR with DV (No.~4) reaches 0.035/0.874/0.924/0.836 in $\mathcal{M}/S_\alpha/E_\phi/F^w_\beta$. Along this SCPR pathway, adding main-only PEG (Nos.~4--5) and then AFE (Nos.~5--7) improves all four metrics at each step, producing the full model.

\begin{table}[!ht]
\centering
{\small
\setlength{\tabcolsep}{1mm}
\begin{tabular}{cc|cccc}
\toprule
Main & Aux. & $\mathcal{M}\downarrow$ & $S_\alpha\uparrow$ & $E_\phi\uparrow$ & $F^w_\beta\uparrow$ \\
\midrule
--  & --  & 0.033 & 0.879 & \textbf{0.932} & 0.841 \\
PEG & PEG & 0.033 & \textbf{0.880} & 0.928 & 0.840 \\
--  & PEG & 0.034 & 0.874 & 0.925 & 0.835 \\
PEG & --  & \textbf{0.032} & \textbf{0.880} & 0.929 & \textbf{0.847} \\
\bottomrule
\end{tabular}
}
\caption{PEG placement across views under scribble supervision with SAM on NC4K.}
\label{tab:advl_placement}
\end{table}

\begin{table}[!ht]
\centering
{\small
\setlength{\tabcolsep}{1mm}
\begin{tabular}{cc|cccc}
\toprule
ADVL & Test PEG & $\mathcal{M}\downarrow$ & $S_\alpha\uparrow$ & $E_\phi\uparrow$ & $F^w_\beta\uparrow$ \\
\midrule
No  & w/  & 0.036 & 0.871 & 0.921 & 0.834 \\
No  & w/o & 0.041 & 0.859 & 0.918 & 0.814 \\
Yes & w/  & \textbf{0.032} & \textbf{0.880} & \textbf{0.929} & \textbf{0.847} \\
Yes & w/o & 0.035 & 0.879 & 0.928 & 0.838 \\
\bottomrule
\end{tabular}
}
\caption{Diagnostic PEG removal at inference under scribble supervision with SAM on NC4K.}
\label{tab:advl_removal}
\end{table}

\noindent\textbf{Effectiveness of ADVL.}
Tables~\ref{tab:advl_placement} and~\ref{tab:advl_removal} examine why PEG is applied only to the main view and whether the PEG-bypassed auxiliary view reduces the shared student's dependence on PEG enhancement.

Table~\ref{tab:advl_placement} shows that main-only PEG yields the lowest $\mathcal{M}$ and highest $F^w_\beta$ while tying for the best $S_\alpha$. Extending PEG to the auxiliary view does not improve the reported metrics. Table~\ref{tab:advl_removal} reports diagnostic PEG removal, while standard inference retains PEG. Without ADVL, its removal decreases $S_\alpha/F^w_\beta$ by 0.012/0.020, whereas the decreases with ADVL are only 0.001/0.009. This smaller degradation suggests that the PEG-bypassed auxiliary view helps the shared student remain predictive without PEG enhancement.

\subsection{Applicability to Salient Object Detection}
To assess applicability beyond COD, we train the same SAMTeacher (SAM) framework under point, box, and scribble supervision on DUTS-TR~\citep{DUTS} and evaluate it on ECSSD~\citep{ECSSD} and DUTS-TE~\citep{DUTS}. Table~\ref{tab:sod} compares it with the SOD methods MFNet~\citep{MFNet}, SCSOD~\citep{SCSOD}, and PSOD~\citep{PSOD}, together with P-COD and SAM-COD. Following standard SOD evaluation, we report $\mathcal{M}$, $S_\alpha$, and $F_\beta^{\max}$. Our box-supervised variant achieves the best results on all three ECSSD metrics, while the scribble-supervised variant leads on all three DUTS-TE metrics. Under matched box and scribble supervision, SAMTeacher outperforms SAM-COD on every reported metric. 
\begin{table}[!ht]
\centering
{\small
\setlength{\tabcolsep}{0.8mm}
\begin{tabular}{l|c|ccc|ccc}
\toprule
\multirow{2}{*}{Method} & \multirow{2}{*}{Annt.} &
\multicolumn{3}{c}{ECSSD (1000)} & \multicolumn{3}{c}{DUTS-TE (5018)} \\
& & $\mathcal{M}\downarrow$ & $S_\alpha\uparrow$ & $F^{\max}_\beta\uparrow$
& $\mathcal{M}\downarrow$ & $S_\alpha\uparrow$ & $F^{\max}_\beta\uparrow$ \\
\midrule
MFNet & S & 0.084 & 0.834 & 0.879 & 0.076 & 0.774 & 0.770 \\
SCSOD & S & 0.049 & 0.881 & 0.914 & 0.049 & 0.853 & 0.858 \\
PSOD & P & 0.036 & 0.913 & 0.935 & 0.045 & 0.853 & 0.858 \\
\midrule
P-COD & P & 0.045 & 0.895 & 0.915 & 0.042 & 0.864 & 0.861 \\
SAM-COD & P & 0.033 & 0.925 & 0.947 & 0.034 & 0.892 & 0.898\\
SAM-COD & B & 0.031 & 0.929 & 0.952 & 0.033 & 0.899 & 0.903\\
SAM-COD & S & 0.034 & 0.921 & 0.944 & 0.033 & 0.898 & 0.901\\
\midrule
Ours (SAM) & P & 0.035 & 0.921 & 0.949 & 0.036 & 0.889 & 0.900 \\
Ours (SAM) & B & \textbf{0.027} & \textbf{0.937} & \textbf{0.960} & 0.027 & 0.909 & 0.913 \\
Ours (SAM) & S & 0.028 & 0.933 & 0.956 & \textbf{0.025} & \textbf{0.914} & \textbf{0.917} \\
\bottomrule
\end{tabular}
}
\caption{Weakly supervised SOD comparison on ECSSD and DUTS-TE. P, B, and S denote point, box, and scribble supervision. Best results are bold.}
\label{tab:sod}
\end{table}

\subsection{Further Analysis of SCPR}

\noindent\textbf{Effect of the Teacher and Annotation Type.}
We compare Offline and SCPR for each combination of frozen teacher (SAM or SAM2.1) and weak annotation (point, box, or scribble), with the student architecture and annotation-specific loss fixed within each comparison. Offline trains the detector on fixed masks generated with annotation-derived prompts. SCPR regenerates the dense targets during training by also supplying the current student's mask logits after warm-up. For scribbles, the annotation-only GRS control resamples scribble-derived points each epoch and regenerates pseudo-labels without the student mask prompt.

Table~\ref{tab:foundation_prompt} shows that SCPR lowers NC4K $\mathcal{M}$ in all six comparisons. With SAM2.1, for example, $\mathcal{M}$ decreases from 0.049 to 0.035 with points, from 0.033 to 0.030 with boxes, and from 0.044 to 0.031 with scribbles. $S_\alpha$ increases for both teachers under point and scribble supervision and decreases by 0.002 and 0.001 for SAM and SAM2.1, respectively, under box supervision. With scribbles, GRS alone lowers $\mathcal{M}$ by 0.001 for SAM and 0.002 for SAM2.1, and adding the student mask prompt yields further decreases of 0.007 and 0.011, respectively.

\begin{table}[t]
\centering
{\small
\setlength{\tabcolsep}{1.25pt}
\begin{tabular}{llcccccc}
\toprule
\multirow{2}{*}{Foundation} & \multirow{2}{*}{Annt.} & \multicolumn{2}{c}{Offline} & \multicolumn{2}{c}{GRS} & \multicolumn{2}{c}{SCPR} \\
\cmidrule(lr){3-4}\cmidrule(lr){5-6}\cmidrule(lr){7-8}
& & $\mathcal{M}\downarrow$ & $S_\alpha\uparrow$ & $\mathcal{M}\downarrow$ & $S_\alpha\uparrow$ & $\mathcal{M}\downarrow$ & $S_\alpha\uparrow$ \\
\midrule
\multirow{3}{*}{SAM} & Point & 0.061 & 0.829 & -- & -- & \textbf{0.044} & \textbf{0.852} \\
& Box & 0.041 & \textbf{0.876} & -- & -- & \textbf{0.035} & 0.874 \\
& Scribble & 0.040 & 0.875 & 0.039 & 0.875 & \textbf{0.032} & \textbf{0.880} \\
\midrule
\multirow{3}{*}{SAM2.1} & Point & 0.049 & 0.856 & -- & -- & \textbf{0.035} & \textbf{0.877} \\
& Box & 0.033 & \textbf{0.892} & -- & -- & \textbf{0.030} & 0.891 \\
& Scribble & 0.044 & 0.867 & 0.042 & 0.871 & \textbf{0.031} & \textbf{0.888} \\
\bottomrule
\end{tabular}
}
\caption{Controlled comparison of Offline, GRS, and SCPR on NC4K. Offline uses fixed pseudo-labels, and GRS applies only to scribble supervision. Dashes denote inapplicable settings. Best results are bold.}
\label{tab:foundation_prompt}
\end{table}

\noindent\textbf{Sensitivity to Student Mask-Prompt Perturbations.}
The pseudo-label trajectories in Fig.~\ref{fig:伪标签折线图} describe training with unperturbed mask prompts. To measure sensitivity to noisy student feedback, we compare scribble-supervised SAMTeacher (SAM) trained with clean and perturbed student mask prompts. After the one-epoch warm-up, we apply a $5\times5$ Gaussian blur and 1\% salt-and-pepper noise to every student mask prompt in the perturbed run. The scribble-derived prompts are retained, and SAM regenerates the dense targets online from the perturbed prompts at each remaining training iteration. We evaluate the trained detectors on four COD benchmarks.

In Table~\ref{tab:prompt_perturbation}, $\mathcal{M}$ increases by 0.001--0.003 on CHAMELEON, COD10K, and NC4K, and decreases by 0.003 on CAMO. On NC4K, $\mathcal{M}/S_\alpha$ changes from 0.032/0.880 to 0.033/0.874. The results quantify sensitivity to this combination of distortions with the human-provided scribble cues in place.

\begin{table*}[t]
\centering
{\small
\setlength{\tabcolsep}{2pt}
\begin{tabular}{l|cccc|cccc|cccc|cccc}
\toprule
\multirow{2}{*}{Mask Prompt} &
\multicolumn{4}{c}{CAMO (250)} &
\multicolumn{4}{c}{CHAMELEON (76)} &
\multicolumn{4}{c}{COD10K (2026)} &
\multicolumn{4}{c}{NC4K (4121)} \\
& $\mathcal{M}\downarrow$ & $S_\alpha\uparrow$ & $E_\phi\uparrow$ & $F^w_\beta\uparrow$
& $\mathcal{M}\downarrow$ & $S_\alpha\uparrow$ & $E_\phi\uparrow$ & $F^w_\beta\uparrow$
& $\mathcal{M}\downarrow$ & $S_\alpha\uparrow$ & $E_\phi\uparrow$ & $F^w_\beta\uparrow$
& $\mathcal{M}\downarrow$ & $S_\alpha\uparrow$ & $E_\phi\uparrow$ & $F^w_\beta\uparrow$ \\
\midrule
Clean &
0.048 & 0.860 & 0.918 & 0.828 &
0.024 & 0.877 & 0.921 & 0.840 &
0.022 & 0.859 & 0.929 & 0.798 &
0.032 & 0.880 & 0.929 & 0.847 \\
Perturbed &
0.045 & 0.868 & 0.918 & 0.840 &
0.027 & 0.865 & 0.908 & 0.819 &
0.024 & 0.850 & 0.923 & 0.785 &
0.033 & 0.874 & 0.926 & 0.839 \\
\bottomrule
\end{tabular}
}
\caption{Effect of perturbing the student mask prompt under scribble supervision with SAM. The two runs differ in whether the student mask prompt is perturbed after warm-up.}
\label{tab:prompt_perturbation}
\end{table*}

\section{Conclusion}
We presented SAMTeacher to replace the fixed supervision used by existing pseudo-label-based SAM-assisted WSCOD pipelines with supervision regenerated online during detector training. Rather than retaining masks generated before training, SCPR supplies the evolving student's detached logits as a mask prompt together with an annotation-derived prompt to a frozen SAM teacher. The regenerated mask supervises the prediction from the same student forward pass without using that prediction directly as a target or propagating gradients through the teacher. PEG distills SAM's image embedding into student features, AFE refines uncertainty-aware decoding, and ADVL regularizes the shared student through a PEG-bypassed auxiliary view. In paired comparisons on NC4K, SCPR achieves lower MAE than offline prompting in all six combinations of SAM or SAM2.1 with point, box, or scribble supervision. Results on salient object detection further suggest applicability beyond COD. SAM and the auxiliary view are required only during training, leaving the main-view student for inference.
\bibliography{main}
\end{document}